\documentclass[a4paper, 10pt, conference]{IEEEtran}      
\usepackage{subcaption}
\usepackage{amsmath,amsfonts}
\usepackage{algorithmic}
\usepackage{algorithm}
\usepackage{array}
\usepackage{textcomp}
\usepackage{stfloats} 
\usepackage{url}
\usepackage{verbatim}
\usepackage{cite}
\usepackage{amsmath,amssymb,amsfonts}
\usepackage{algorithm}
\usepackage{algorithmic}
\usepackage{graphicx}
\usepackage{textcomp}
\usepackage{booktabs}
\usepackage{multirow}
\usepackage{array}
\usepackage{xcolor}
\usepackage{url}

\newcolumntype{L}[1]{>{\raggedright\arraybackslash}p{#1}}

\usepackage{microtype}
\usepackage{tikz}
\usetikzlibrary{arrows.meta,positioning}

\usepackage{graphicx}
\usepackage{cite}

\usepackage{amssymb}
\usepackage{orcidlink}
\usepackage{overpic}

\usepackage{graphicx} 
\usepackage{tabularx}
\usepackage{graphicx}
\usepackage{longtable}
\usepackage{booktabs}
\usepackage{lscape}
\usepackage{multirow}
\usetikzlibrary{arrows.meta,positioning}

\usepackage{tikz}
\hypersetup{hidelinks}
\title{\LARGE \bf
Rack-to-Bin Hierarchical Localization and Visual Refinement for Autonomous UAV Warehouse Inspection
}
\author{
\IEEEauthorblockN{Van Tong Nguyen\textsuperscript{1},
Thang Tran Viet\textsuperscript{1},
Van Bang Nguyen\textsuperscript{1},
Xiem HoangVan\textsuperscript{1}$^{*}$~\orcidlink{0000-0002-7524-6529},
and Thanh Nguyen Canh\textsuperscript{1,2}~\orcidlink{/0000-0001-6332-1002}}
\IEEEauthorblockA{\textsuperscript{1}University of Engineering and Technology, Vietnam National University, 10000, Hanoi, Vietnam.}
\IEEEauthorblockA{\textsuperscript{2}School of Information Science, Japan Advanced Institute of Science and Technology, Nomi, 923-1211, Ishikawa, Japan.}
\IEEEauthorblockA{*Corresponding author: \tt xiemhoang@vnu.edu.vn}
}

\begin{document}

\maketitle
\thispagestyle{empty}
\pagestyle{empty}

\begin{abstract}
Autonomous unmanned aerial vehicles (UAVs) provide a flexible solution for inventory inspection in indoor warehouses, where GPS signals are often unavailable and storage racks are arranged in narrow aisles. This paper presents an integrated UAV inspection system based on a fiducial-anchored coarse-to-fine strategy. First, the UAV navigates toward the target rack using a LiDAR-based OctoMap and a collision-aware path planner. After reaching the rack area, a rack-level AprilTag is detected and combined with the known rack geometry to estimate the nominal position of the selected bin. Because small position errors can remain after global navigation, a proportional visual-servoing method uses the QR code position in the camera image to refine the final inspection pose before decoding. The system is evaluated in a custom Gazebo warehouse with narrow aisles. Under Point-LIO localization, the proposed method increases the capture success rate from 10.42\% to 86.05\% of eligible trials and reduces the mean per-axis capture errors to approximately 2.3 cm. Local visual refinement further reduces the image-space alignment error from 212.67 to 24.34 pixels. These simulation results show improved final viewpoint accuracy for UAV inventory inspection in GPS-denied warehouses.
\end{abstract}
\begin{IEEEkeywords}
    Localization, autonomous UAV, warehouse inspection
\end{IEEEkeywords}


\section{INTRODUCTION}
\label{sec:introduction}

Warehouse inventory inspection is an important task in modern logistics, where stored goods must be checked accurately and regularly~\cite{pore2026review}. In traditional warehouses, workers manually access high shelves and verify labels or products, which is time-consuming, labor-intensive, and unsafe at high rack levels. Unmanned aerial vehicles (UAVs) provide a promising alternative because they can move in three-dimensional space and access storage locations at different heights without fixed rails or lifting equipment \cite{malang2023uav,beul2018fast}. However, autonomous UAV operation in indoor warehouses remains challenging. 

Global Navigation Satellite System (GNSS) signals are usually unreliable indoors, while warehouse scenes contain repetitive racks and narrow aisles, which makes localization and safe navigation difficult. Previous studies have addressed indoor UAV localization using Graph-SLAM, fiducial markers, visual-inertial estimation, UWB, and LiDAR-inertial odometry \cite{moura2021graph,kayhani2022tag,bertoni2022indoor,macoir2019uwb}. More general UAV systems have also demonstrated reliable autonomous flight in cluttered and GPS-denied environments \cite{mohta2018fast,petrlik2020robust}. For map-based planning, OctoMap provides an efficient 3D occupancy representation that can support collision-aware navigation \cite{hornung2013octomap}.

On the other hand, several UAV systems have been developed specifically for warehouse inventory and inspection tasks. Beul \textit{et al.} \cite{beul2018fast} presented a UAV system for fast autonomous inventory flight using LiDAR-based localization and onboard sensing. Kwon \textit{et al.} \cite{kwon2020robust} focused on robust navigation for warehouse inventory applications, while WareVision \cite{kalinov2020warevision} combined barcode detection with UAV trajectory optimization. Ekici \textit{et al.} \cite{ekici2023warehouse} used virtual ArUco markers for indoor positioning and product counting in a simulated warehouse. Zhang \textit{et al.} \cite{zhang2024autonomous} combined fiducial markers with path planning for autonomous warehouse inventory, and Lin \textit{et al.} \cite{lin2024development} investigated multiple positioning methods and viewpoint adjustment for warehouse inspection. Recent systems have increasingly combined autonomous navigation, fiducial-based localization, barcode or QR code recognition, and inventory management in integrated warehouse inspection pipelines \cite{pore2026qr,singkhamfu2026intelligent,alsulami2026barcode}. However, small localization and tracking errors may remain after the UAV reaches the target area, which can still cause significant image misalignment during close-range inspection. Fiducial markers can provide accurate relative pose information \cite{wang2016apriltag2,kalaitzakis2021fiducial}, while visual servoing can further adjust the robot position using image or pose feedback \cite{chaumette2006visual}. Similar visual alignment methods have also been applied to UAVs for marker-based positioning and QR code observation \cite{ouerdane2024visual}. Other systems avoid fiducials, e.g., RFID-based inventories \cite{alajami2022rfid} or infrastructure-free aerial--ground capture \cite{chaffilla2025aerialground}, and image-based flight control corrects a UAV's position relative to a visual target \cite{zhong2020image}.

To address this problem, we propose an integrated UAV inspection system for structured indoor warehouses using this fiducial-anchored coarse-to-fine strategy. The UAV first navigates to the selected rack with LiDAR-based OctoMap navigation, a rack-level AprilTag and the known rack geometry give the nominal bin pose, and QR-based visual feedback refines the viewpoint before decoding. Compared with the marker- and QR-based systems in~\cite{zhang2024autonomous,lin2024development,pore2026qr}, which use markers or QR codes for positioning, navigation, or label reading, we focus on the terminal viewpoint: rack-level anchoring and bin-level image-space refinement are separated, and their individual effects on the final capture error are quantified. We do not claim novelty for the individual components (OctoMap/A* navigation, AprilTag detection, proportional servoing); the contribution lies in their hierarchical composition and its ablation. The main contributions are summarized as follows:

\begin{itemize}
    \item A hierarchical rack-to-bin localization scheme that estimates multiple bin inspection poses from a single rack-level fiducial anchor and known rack geometry.

    \item A terminal-error-aware coarse-to-fine inspection strategy that combines global navigation with local image-space refinement, reducing the dependence of final inspection accuracy on global localization accuracy.

    \item An end-to-end UAV inspection system integrating localization, navigation, visual refinement, and inventory verification, with quantitative evaluation under simulated GNSS and Point-LIO localization.
\end{itemize}

\section{Proposed System and Methodology}
\label{sec:method}

\subsection{Problem Statement}
\label{sec:problem}

Consider a warehouse defined in a fixed world frame $W$ and
containing a set of racks $\mathcal{R}$. Each rack contains $n_c$
columns and $n_l$ levels. A storage bin is represented by $b=(r,c,l)$, where $r$ denotes the rack, $c$ the column, and $l$ the level. Bold symbols denote vectors and matrices, $(\cdot)^{T}$ is the transpose, $\|\cdot\|_2$ the Euclidean norm, and hats denote expected (database) values rather than estimates.
The inventory database stores the expected information of each bin as:

\begin{equation}
\hat{y}_b = (\hat{\pi}_b, \hat{q}_b),
\label{eq:expected_record}
\end{equation}

where $\hat{\pi}_b$ and $\hat{q}_b$ denote the expected part number
and quantity, respectively.
Given a target bin $b^\star=(r,c^\star,l^\star)$, the inspection
is formulated as a coarse-to-fine localization problem.
In the coarse stage, the nominal inspection pose is obtained
from the rack-anchor pose and the known rack geometry:
\begin{equation}
\mathbf{x}^{\mathrm{nom}}_{b^\star}
=
f_{\mathrm{geo}}
\left(
{}^{W}\mathbf{T}_{A},
b^\star,
\mathcal{G}_{r}
\right),
\end{equation}

where ${}^{W}\mathbf{T}_{A}$ is the estimated rack-anchor pose
and $\mathcal{G}_{r}$ denotes the rack geometry; $f_{\mathrm{geo}}(\cdot)$ maps the anchor pose, bin index, and rack geometry to the nominal pose and is given explicitly by Eqs.~(\ref{eq:bin_offset})--(\ref{eq:capture_pose}). The UAV then
uses collision-aware navigation to approach
$\mathbf{x}^{\mathrm{nom}}_{b^\star}$. 
Because residual localization and tracking errors may remain,
the final viewpoint is refined in image space. Let $\mathbf{e}^{\mathrm{img}}_{k}=[\Delta u_k\ \Delta v_k]^{T}$ denote the QR code center offset from the image center. The local refinement iteratively reduces $E_{\mathrm{img},k}=\|\mathbf{e}^{\mathrm{img}}_{k}\|_2$
while the standoff distance and camera heading are
maintained by the coarse stage, until $|\Delta u|<\epsilon_u$ and $|\Delta v|<\epsilon_v$.
At the final pose, the UAV decodes the QR code to obtain
$y_{b^\star}=(\pi_{b^\star},q_{b^\star})$ and compares it with the expected record
$\hat{y}_{b^\star}$ to verify the inventory status of bin $b^\star$.

\subsection{System Architecture}
\label{sec:architecture}

\begin{figure}[!t]
    \centering
    \includegraphics[width=0.99\linewidth]{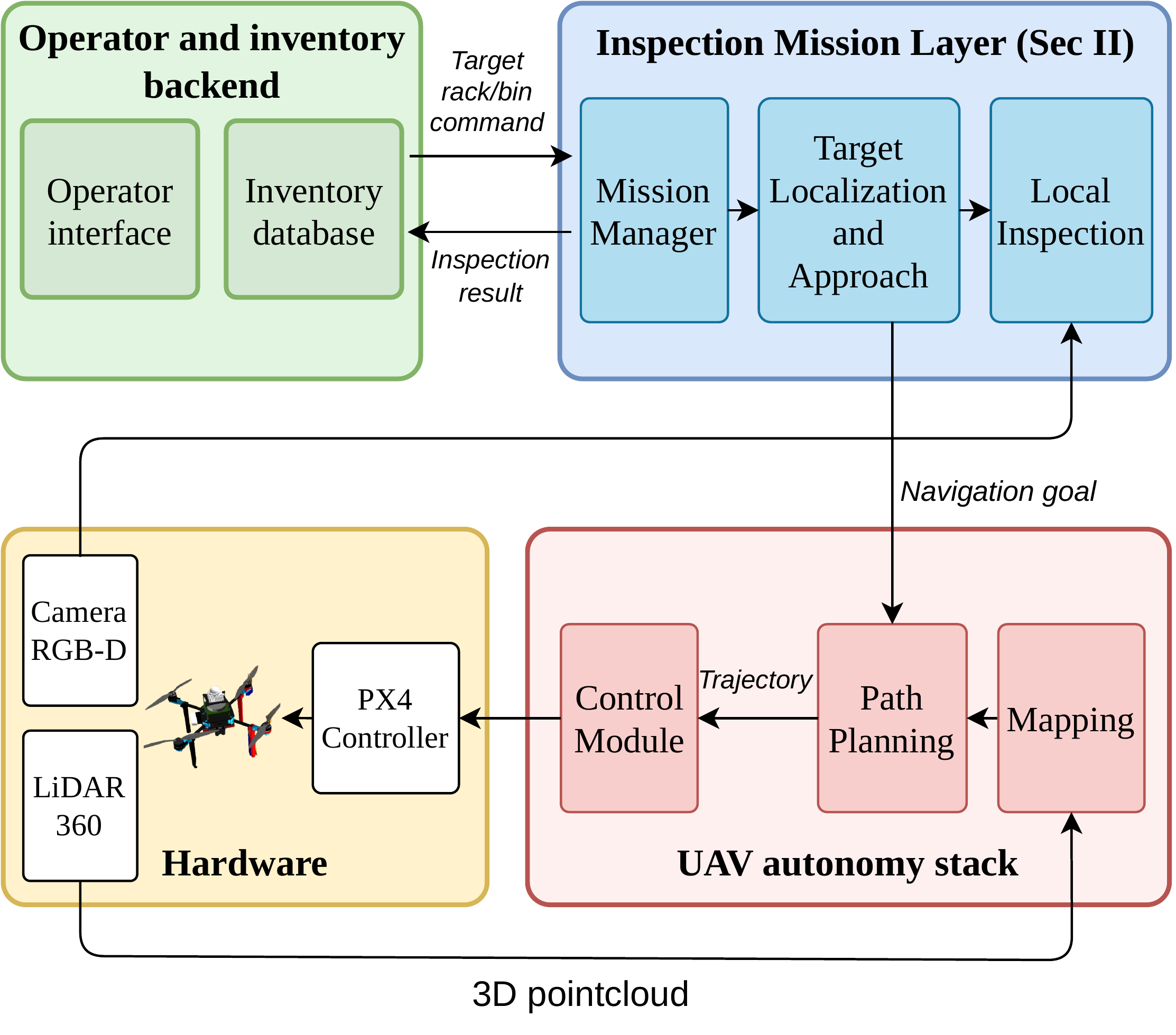}
    \caption{Overall architecture of the proposed UAV warehouse inspection system.}
    \label{fig:overview}
\end{figure}

Fig.~\ref{fig:overview} shows the overall architecture of the proposed
UAV warehouse inspection system. It consists of four main components:
the operator and inventory backend, the inspection mission layer, the
UAV autonomy stack, and the UAV platform.
The inspection starts when the operator selects a target rack and bin.
The inspection mission layer acts as the high-level task coordinator
and contains three main modules: mission management, target
localization and approach, and local inspection.

The UAV autonomy stack handles localization, mapping, path planning, trajectory tracking, and flight control, sending motion references to the PX4 flight controller. The target platform follows the common flight-controller and companion-computer architecture used in research UAV systems~\cite{hert2023mrsdrone}; Table~\ref{tab:hardware} summarizes the main hardware components, which the simulated UAV in Fig.~\ref{fig:env}(b) mirrors. All results in this paper are obtained in simulation.

\begin{table}[!t]
\caption{Target Platform}
\label{tab:hardware}
\centering
\footnotesize
\renewcommand{\arraystretch}{1.05}
\setlength{\tabcolsep}{3pt}
\begin{tabularx}{\columnwidth}{@{}l l X@{}}
\toprule
\textbf{Component} & \textbf{Model} & \textbf{Role} \\
\midrule
Flight controller & Pixhawk 6X + PX4 & Low-level flight control \\
Onboard computer & Jetson Orin NX & Autonomy and perception \\
3D LiDAR & Livox Mid-360 & Localization, mapping, obstacle monitoring \\
Front camera & Intel RealSense D435i & AprilTag and QR code detection \\
Rangefinder & Downward ToF & Height measurement \\
\bottomrule
\end{tabularx}
\end{table}

\subsection{Mission Management and Inspection Sequencing}
\label{sec:mission_management}

The mission manager converts an operator request into a sequence of
inspection actions. The selected rack and bin are retrieved from the
semantic BIN map using the bin index of Sec.~\ref{sec:problem}
together with the known rack geometry.
A single rack-level fiducial anchor provides
a common spatial reference for all bins, while individual bin positions
are inferred from the known rack layout.

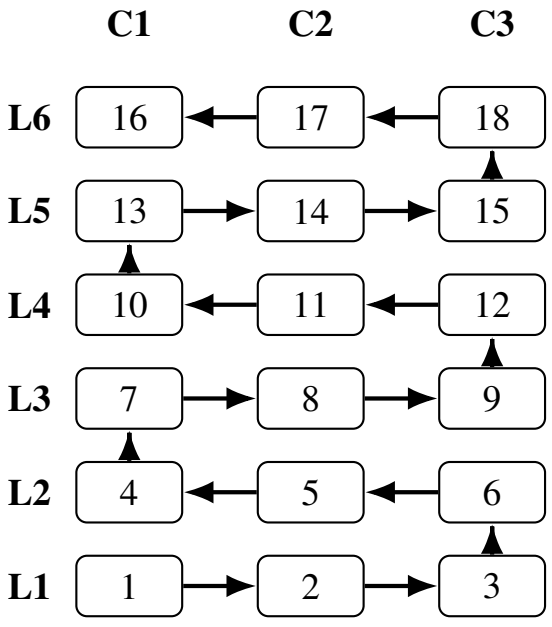
\begin{figure}[h]
\centering
\begin{tikzpicture}[
    x=1.2cm, y=0.62cm,
    box/.style={
        draw,
        rounded corners=2pt,
        minimum width=0.7cm,
        minimum height=0.40cm,
        align=center,
        inner sep=1pt,
        font=\scriptsize
    },
    flow/.style={
        -{Latex[length=2mm,width=1.5mm]},
        thick
    }
]

\node[font=\scriptsize\bfseries] at (1,7) {C1};
\node[font=\scriptsize\bfseries] at (2,7) {C2};
\node[font=\scriptsize\bfseries] at (3,7) {C3};

\node[font=\scriptsize\bfseries] at (0.45,6) {L6};
\node[font=\scriptsize\bfseries] at (0.45,5) {L5};
\node[font=\scriptsize\bfseries] at (0.45,4) {L4};
\node[font=\scriptsize\bfseries] at (0.45,3) {L3};
\node[font=\scriptsize\bfseries] at (0.45,2) {L2};
\node[font=\scriptsize\bfseries] at (0.45,1) {L1};

\node[box] (b16) at (1,6) {16};
\node[box] (b17) at (2,6) {17};
\node[box] (b18) at (3,6) {18};

\node[box] (b13) at (1,5) {13};
\node[box] (b14) at (2,5) {14};
\node[box] (b15) at (3,5) {15};

\node[box] (b10) at (1,4) {10};
\node[box] (b11) at (2,4) {11};
\node[box] (b12) at (3,4) {12};

\node[box] (b7)  at (1,3) {7};
\node[box] (b8)  at (2,3) {8};
\node[box] (b9)  at (3,3) {9};

\node[box] (b4)  at (1,2) {4};
\node[box] (b5)  at (2,2) {5};
\node[box] (b6)  at (3,2) {6};

\node[box] (b1)  at (1,1) {1};
\node[box] (b2)  at (2,1) {2};
\node[box] (b3)  at (3,1) {3};

\draw[flow] (b1.east) -- (b2.west);
\draw[flow] (b2.east) -- (b3.west);

\draw[flow] (b6.west) -- (b5.east);
\draw[flow] (b5.west) -- (b4.east);

\draw[flow] (b7.east) -- (b8.west);
\draw[flow] (b8.east) -- (b9.west);

\draw[flow] (b12.west) -- (b11.east);
\draw[flow] (b11.west) -- (b10.east);

\draw[flow] (b13.east) -- (b14.west);
\draw[flow] (b14.east) -- (b15.west);

\draw[flow] (b18.west) -- (b17.east);
\draw[flow] (b17.west) -- (b16.east);

\draw[flow] (b3.north) -- ++(0,0.3) -| (b6.south);
\draw[flow] (b4.north) -- ++(0,0.3) -| (b7.south);
\draw[flow] (b9.north) -- ++(0,0.3) -| (b12.south);
\draw[flow] (b10.north) -- ++(0,0.3) -| (b13.south);
\draw[flow] (b15.north) -- ++(0,0.3) -| (b18.south);

\end{tikzpicture}
\caption{Boustrophedon inspection sequence for a rack with $n_c=3$ columns and $n_l=6$ levels.}
\label{fig:zigzag}
\end{figure}

For a single-bin request, the mission follows five states:
\textit{Rack Approach}, \textit{Rack Localization},
\textit{Bin Approach}, \textit{Local Inspection}, and
\textit{Completed}. Each transition occurs only after the current stage
has been completed successfully.
For multiple bins on the same rack, the mission manager generates a
boustrophedon sequence to reduce unnecessary motion. The traversal
direction alternates between adjacent rack levels, as illustrated in
Fig.~\ref{fig:zigzag}.

\subsection{Fiducial-Anchored Target Localization and Approach}
\label{sec:target_localization}

For the selected target bin, the UAV first approaches the corresponding
rack until the rack-level AprilTag is visible to the front camera.
The marker provides a common spatial anchor for all bins on the rack.
Let $W$ denote the world frame, $B$ the UAV body frame, $C$ the camera frame, and $A$ the
rack-anchor frame. Here, ${}^{X}\mathbf{T}_{Y}\in SE(3)$ (the special Euclidean group) denotes
the rigid-body transformation from frame $Y$ to frame $X$.
When the rack marker is detected, its pose relative to the camera is
obtained as ${}^{C}\mathbf{T}_{A}$. Using the current camera pose
${}^{W}\mathbf{T}_{C}={}^{W}\mathbf{T}_{B}\,{}^{B}\mathbf{T}_{C}$, where ${}^{W}\mathbf{T}_{B}$ is the body pose from the localization module (simulated GNSS or Point-LIO) and ${}^{B}\mathbf{T}_{C}$ is the fixed camera-to-body extrinsic transform, the rack-anchor pose in the world frame is

\begin{equation}
{}^{W}\mathbf{T}_{A}
=
{}^{W}\mathbf{T}_{C}\,
{}^{C}\mathbf{T}_{A}.
\label{eq:anchor_pose}
\end{equation}

The anchor frame is defined such that its $x$-axis follows the rack
horizontal direction, its $y$-axis points outward from the rack, and
its $z$-axis points upward. For a target bin $b=(r,c,l)$, the relative
offset from the rack anchor to the desired inspection viewpoint is

\begin{equation}
\Delta\mathbf{p}_{b}
=
\begin{bmatrix}
d_0+(c-1)d_c\\
d_{\mathrm{st}}\\
h_0+(l-1)d_l
\end{bmatrix},
\label{eq:bin_offset}
\end{equation}

where $d_c$ and $d_l$ are the horizontal and vertical bin spacings,
$d_0$ and $h_0$ are the horizontal and vertical offsets of the first
bin relative to the rack anchor, and $d_{\mathrm{st}}$ is the desired
inspection standoff distance.

\begin{figure}[h]
    \centering
    \begin{subfigure}[b]{0.47\linewidth}
        \centering
        \includegraphics[width=\linewidth]{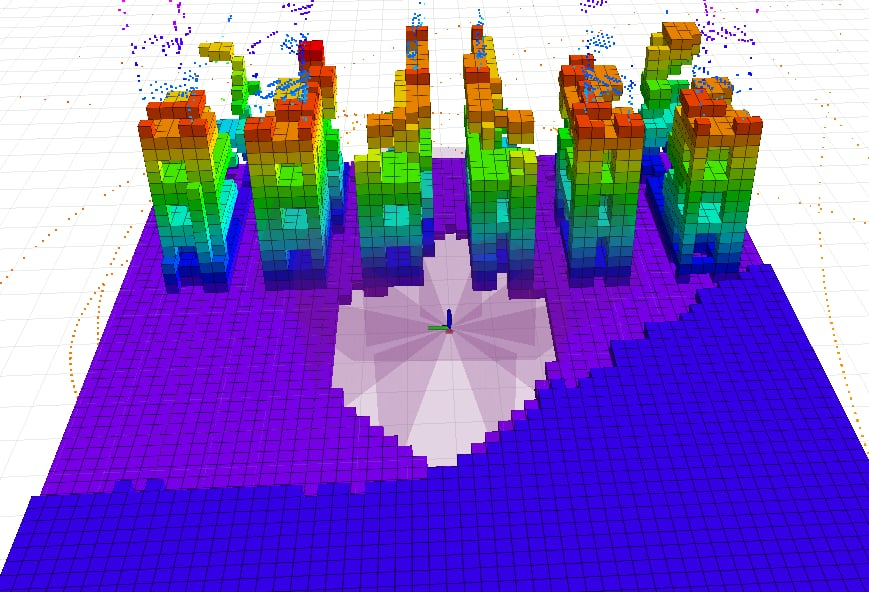}
        \caption{\footnotesize OctoMap}
    \end{subfigure}\hfill
    \begin{subfigure}[b]{0.47\linewidth}
        \centering
        \includegraphics[width=\linewidth,height=0.7\linewidth]{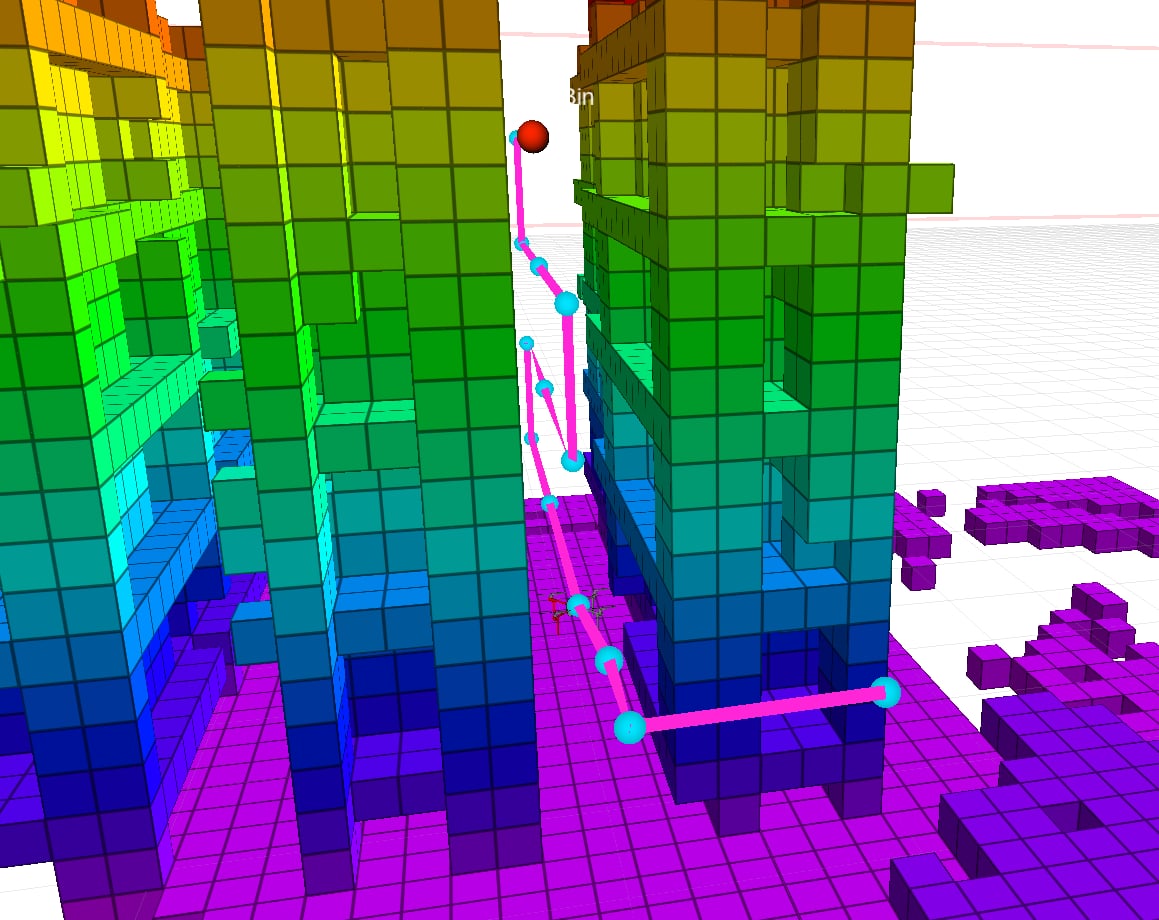}
        \caption{\footnotesize Planned path}
    \end{subfigure}
    \caption{OctoMap-based 3D occupancy representation and A* path used for
    collision-aware UAV navigation in the simulated warehouse.}
    \label{fig:octomap}
\end{figure}

The nominal capture position is then calculated as

\begin{equation}
\mathbf{p}_b^{\mathrm{nom}}
=
\mathbf{p}_{A}
+
\mathbf{R}_{A}\Delta\mathbf{p}_b,
\label{eq:nominal_position}
\end{equation}

where $\mathbf{p}_{A}$ and $\mathbf{R}_{A}$ are obtained from
${}^{W}\mathbf{T}_{A}$. The complete nominal capture pose is

\begin{equation}
\mathbf{x}_b^{\mathrm{nom}}
=
\left(
\mathbf{p}_b^{\mathrm{nom}},
\psi_b^{\mathrm{nom}}
\right),
\label{eq:capture_pose}
\end{equation}

where $\psi_b^{\mathrm{nom}}$ is selected so that the front camera
faces the rack.
The nominal capture pose is sent to the UAV autonomy stack as
a navigation goal. The Livox Mid-360 provides the 3D point
cloud used to maintain a 3D OctoMap of the warehouse. An
A* search is then performed over the occupancy representation
to obtain a collision-free path toward the target pose, as shown in
Fig.~\ref{fig:octomap}.

The planned trajectory is tracked by the UAV controller and executed through PX4, while LiDAR data are continuously used for mapping and obstacle monitoring. A reactive bumper, a simple repulsive-type reaction in the spirit of~\cite{khatib1986realtime}, provides an additional safety layer by adjusting the commanded motion when obstacles are detected within $d_{\mathrm{safe}}$, complementing the global planner in handling nearby obstacles and tracking errors. The rack anchor and known rack geometry provide a coarse target pose, while residual localization and flight errors are corrected during local inspection.
\subsection{Local Inspection and Inventory Verification}
\label{sec:local_inspection}

After the UAV reaches the nominal capture pose, the system switches to
local visual refinement. The front camera detects the QR code attached
to the target bin. Let the detected QR code center in the image plane be
$\mathbf{u}_q =
\begin{bmatrix}
u_q & v_q
\end{bmatrix}^{T},
$ and the image center be
$\mathbf{u}_c =
\begin{bmatrix}
u_c & v_c
\end{bmatrix}^{T}.$ The image-space alignment errors are: 

\begin{equation}
\Delta u = u_q-u_c,
\qquad
\Delta v = v_q-v_c.
\label{eq:image_error}
\end{equation}

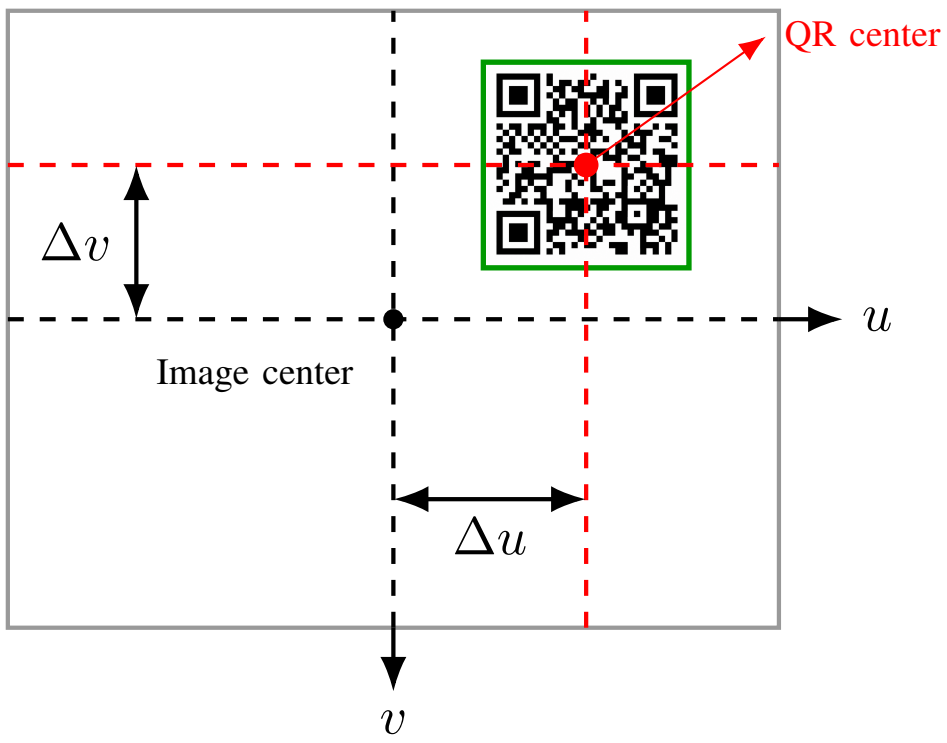
\begin{figure}[h]
\centering
\begin{tikzpicture}[scale=0.85, >=Latex]

        \draw[gray!80, line width=0.8pt]
            (-3,-2.4) rectangle (3,2.4);

        \coordinate (imgcenter) at (0,0);

        \draw[dashed, thick] (0,-2.4) -- (0,2.4);
        \draw[dashed, thick] (-3,0) -- (3,0);

        \draw[->, thick] (3,0) -- (3.5,0);
        \node[right] at (3.5,0) {\textbf{$u$}};

        \draw[->, thick] (0,-2.4) -- (0,-2.9);
        \node[below] at (0,-2.9) {\textbf{$v$}};

        \coordinate (qrbl) at (0.70,0.40);
        \coordinate (qrtr) at (2.30,2.00);

        \node[anchor=south west, inner sep=0pt] at (qrbl)
        {
            \includegraphics[
                width=1.36cm,
                height=1.36cm
            ]{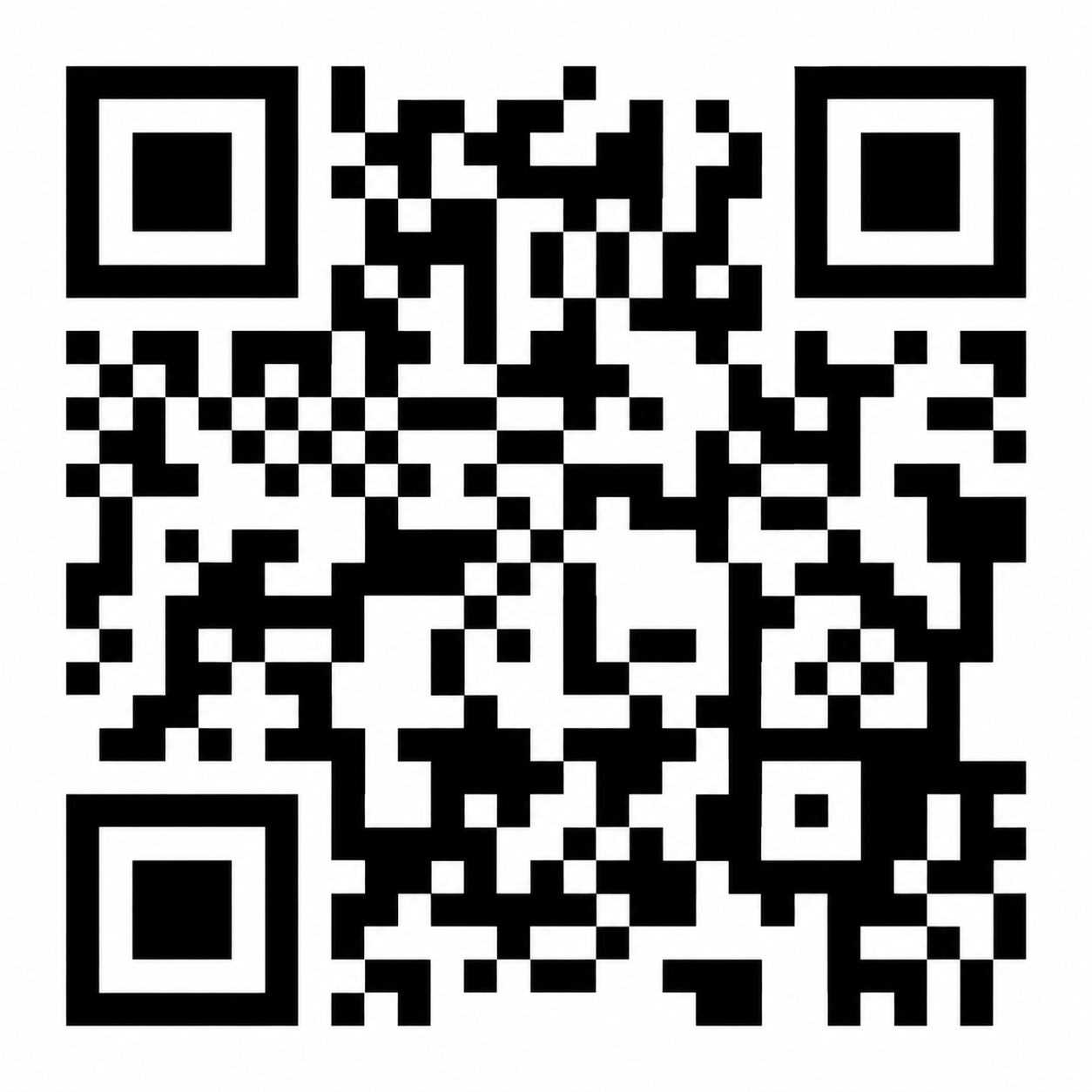}
        };

        \draw[green!60!black, line width=1.0pt]
            (qrbl) rectangle (qrtr);

        \filldraw[black] (imgcenter) circle (2pt);

        \node[
            below left,
            xshift=-4pt,
            yshift=-4pt
        ] at (imgcenter)
        {\scriptsize Image center};

        \coordinate (qrcenter) at (1.50,1.20);
        \coordinate (qrlabel) at (2.90,2.20);

        \filldraw[red] (qrcenter) circle (2.5pt);

        \draw[
            red,
            thin,
            -{Latex[length=1.8mm]}
        ] (qrcenter) -- (qrlabel);

        \node[
            right,
            text=red,
            font=\scriptsize
        ] at (qrlabel)
        {QR center};

        \draw[red, dashed, thick]
            (-3,1.20) -- (3,1.20);

        \draw[red, dashed, thick]
            (1.50,-2.4) -- (1.50,2.4);

        \draw[<->, thick]
            (0,-1.40) -- (1.50,-1.40);

        \node[below]
            at (0.75,-1.40)
            {$\Delta u$};

        \draw[<->, thick]
            (-2.0,0) -- (-2.0,1.20);

        \node[left]
            at (-2.05,0.60)
            {$\Delta v$};

    \end{tikzpicture}
\caption{QR code alignment error in the image plane. $\Delta u$ and $\Delta v$ are the horizontal and vertical pixel offsets between the QR center and the image center.}
\label{fig:qr_alignment}
\end{figure}

Fig.~\ref{fig:qr_alignment} illustrates these two errors.  If the QR code is not sufficiently centered, a proportional local correction is generated in the rack-anchor frame:

\begin{equation}
{}^{A}\mathbf{p}_{k+1}
=
{}^{A}\mathbf{p}_{k}
+
\begin{bmatrix}
k_u\Delta u_k\\
0\\
-k_v\Delta v_k
\end{bmatrix},
\label{eq:visual_servo}
\end{equation}

where ${}^{A}\mathbf{p}_k$ is the UAV position in the rack-anchor frame and $k_u,k_v$ are proportional gains (m/px). Eq.~\eqref{eq:visual_servo} assumes that the depth to the label is close to $d_{\mathrm{st}}$ (one pixel $\approx d_{\mathrm{st}}/f$~m, with $f$ the focal length in pixels) and that the camera faces the rack, so the image $u$- and $v$-axes align with the anchor $x$- and $z$-axes; the gains are kept at or below this scale to avoid overshoot. The updated position is mapped to the world frame by ${}^{W}\mathbf{T}_{A}$ and sent to the autonomy stack as a position goal with fixed heading.
The loop stops when $|\Delta u|<\epsilon_u$ and $|\Delta v|<\epsilon_v$, or after $K$ correction steps. If no QR code is detected, the UAV holds its position and the step is consumed; if several codes are visible, the one closest to the image center is tracked. When the loop ends, the QR code is decoded from the current viewpoint and the observed inventory record is
\begin{equation}
y_b =
(\pi_b,q_b),
\label{eq:observed_record}
\end{equation}

It is compared with the expected inventory record in Eq.~\ref{eq:expected_record}. The verification result is: 

\begin{equation}
s_b=
\begin{cases}
\text{Matched},
&
\pi_b=\hat{\pi}_b
\text{ and }
q_b=\hat{q}_b,\\
\text{Mismatch},
&
\text{a payload is decoded, otherwise},\\
\text{Unread},
&
\text{no payload is decoded.}
\end{cases}
\label{eq:match}
\end{equation}

The result is then returned to the mission manager. If another bin
remains in the inspection sequence, the next target is selected;
otherwise, the mission is completed.

\begin{algorithm}[!t]
\caption{Coarse-to-fine bin inspection}
\label{alg:gotobin}
\footnotesize
\begin{algorithmic}[1]

\REQUIRE Target bin $b^\star=(r,c^\star,l^\star)$,
BIN map, current UAV state

\STATE \textbf{Coarse approach:} navigate to the target rack; detect anchor $A$ and estimate ${}^{W}\mathbf{T}_{A}$ using \eqref{eq:anchor_pose}; compute $\mathbf{x}_{b^\star}^{\mathrm{nom}}$ using \eqref{eq:bin_offset}--\eqref{eq:capture_pose}; navigate to $\mathbf{x}_{b^\star}^{\mathrm{nom}}$

\STATE \textbf{Local visual refinement:}
\FOR{$k=1$ \TO $K$}
    \STATE Detect the target QR code (hold if none); compute $(\Delta u_k,\Delta v_k)$ using \eqref{eq:image_error}

    \IF{$|\Delta u_k|<\epsilon_u$ \AND
        $|\Delta v_k|<\epsilon_v$}
        \STATE \textbf{break}
    \ENDIF

    \STATE Compute the correction using \eqref{eq:visual_servo} and send it to the autonomy stack
\ENDFOR

\STATE \textbf{Inventory verification:} decode the QR code (if any) to obtain $y_{b^\star}$; evaluate $s_{b^\star}$ using \eqref{eq:match}; return $s_{b^\star}$ to the mission manager

\end{algorithmic}
\end{algorithm}

\section{Experiments}  
\label{sec:results}

\subsection{Experimental Setup}

\begin{figure}[h]
    \centering

    \begin{subfigure}[b]{0.50\linewidth}
        \centering
        \includegraphics[width=\linewidth]{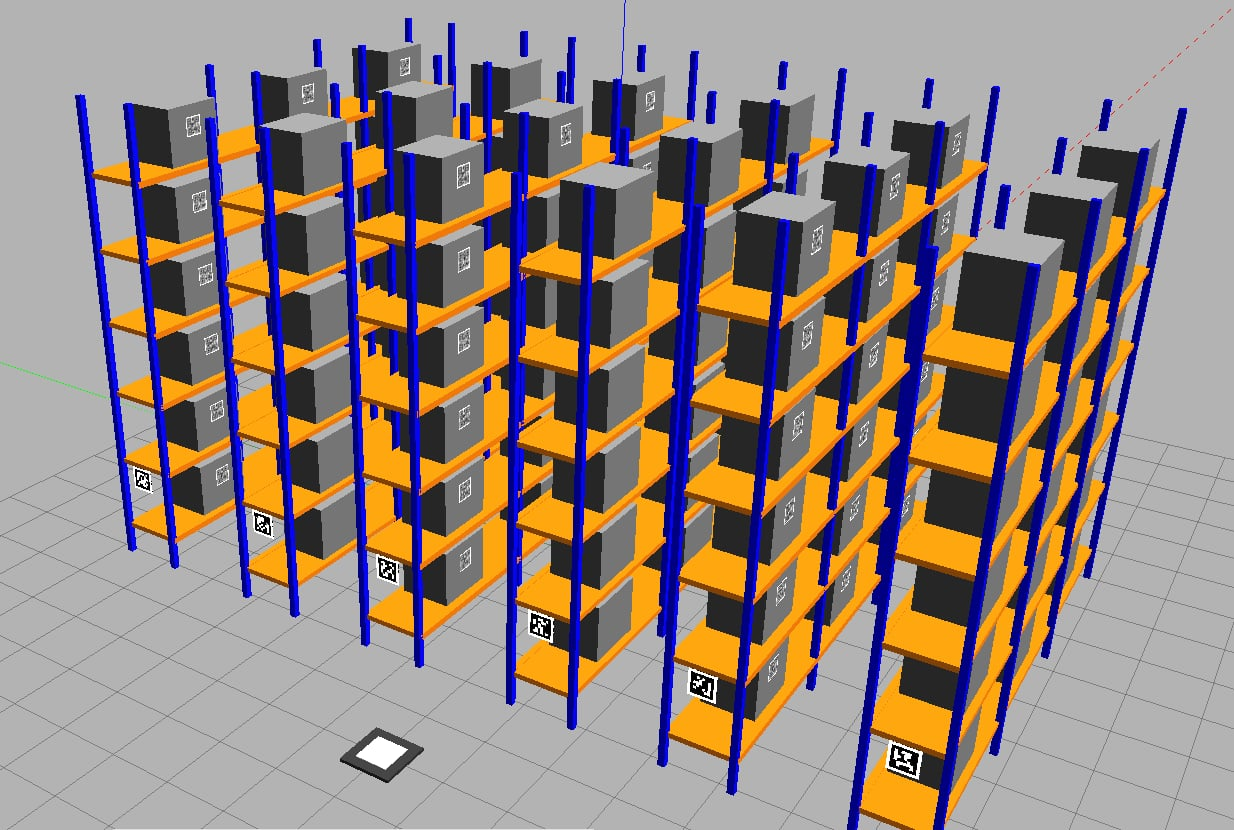}
        \caption{\footnotesize Simulation environment}
    \end{subfigure}
    \hfill
    \begin{subfigure}[b]{0.4\linewidth}
        \centering
        \includegraphics[width=\linewidth]{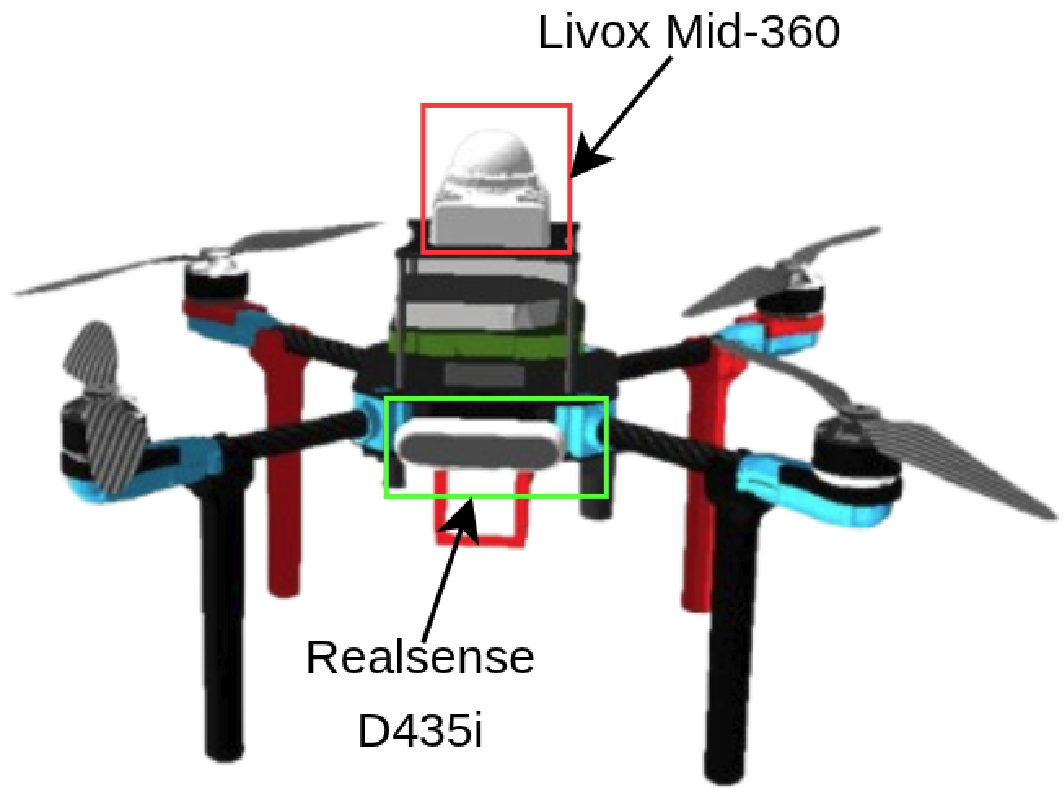}
        \caption{\footnotesize Simulated UAV model}
    \end{subfigure}

    \caption{Simulation setup.}
    \label{fig:env}
\end{figure}

\textit{Simulation Environment: }The proposed UAV inspection system is evaluated in a custom warehouse environment developed in Gazebo with ROS Noetic, while RViz is used for visualization. As shown in Fig.~\ref{fig:env}, the environment contains six storage racks arranged into three aisles, with 18 bins on each rack.
The UAV is equipped with a Livox Mid-360 3D LiDAR for OctoMap-based navigation and a front RGB-D camera for AprilTag detection and QR code inspection. Each rack contains one anchor AprilTag, which is used together with the known rack geometry to estimate the nominal capture pose of the selected bin. The conclusions are limited to these simulated conditions.
Three experiments are conducted. E1 evaluates the coarse-to-fine bin navigation strategy, E2 evaluates obstacle avoidance in narrow aisles, and E3 evaluates QR-based local inspection.

\textit{Evaluation Metrics:}
For E1, 54 bins are requested per variant (the same bins for all variants). A trial is \emph{invalid} if interrupted by an infrastructure-related failure unrelated to the evaluated method; invalid trials are excluded, and the remaining $54-N_{\mathrm{inv}}$ are \emph{eligible}. An eligible trial is \emph{valid} if it ends with a recorded capture pose; errors are computed over valid trials, and other eligible trials count as unsuccessful. A trial is \emph{successful} if $|e_x|<5$~cm and $|e_z|<5$~cm, where $e_x$ and $e_z$ are the horizontal and vertical offsets between the camera center and the desired inspection viewpoint, measured from Gazebo ground truth. They are mean per-axis absolute errors, not a full 3D pose error. We report success over eligible trials and over all 54 requested bins.
For E2, navigation safety is evaluated using the success rate,
collision count, minimum obstacle clearance, and travel distance.
For E3, the final inspection performance is measured by the image
alignment error, QR code decoding rate, and inspection time. The image
alignment error is $E_{\mathrm{img}}=\sqrt{\Delta u^2+\Delta v^2}$.

\subsection{Experimental Results}

\begin{figure*}[!t]
    \centering
    \includegraphics[width=0.92\linewidth]{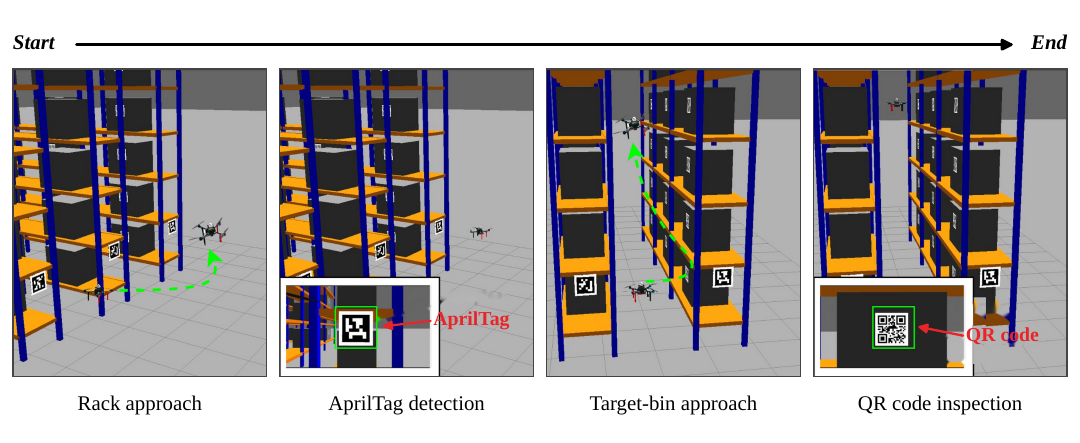}
    \caption{Qualitative demonstration of the UAV inspection mission in simulation, showing the sequence from the initial state to rack approach, AprilTag detection, target-bin approach, and QR code detection.}
    \label{fig:placeholder}
\end{figure*}

Fig.~\ref{fig:placeholder} shows representative stages of the inspection process. The UAV detects the rack anchor, estimates the target-bin pose from it and the known rack geometry, and moves to the nominal inspection position.

\subsubsection{E1: Bin Navigation Capture Accuracy}
E1 compares three variants: \textit{Map only} (navigation to the map-derived pose), \textit{Anchor} (rack-anchor pose, no servoing), and \textit{Anchor+servo}. Each variant is evaluated under simulated GNSS and Point-LIO localization with the success criterion defined above.
\begin{table*}[!t]
\caption{E1: Capture accuracy of bin navigation (mean absolute per-axis error $\pm$ std over valid trials). Succ.: $|e_x|,|e_z|<5$~cm, over eligible trials / all 54 requested bins.}
\label{tab:e1}
\centering
\footnotesize
\renewcommand{\arraystretch}{1.08}
\begin{tabular*}{\textwidth}{@{\extracolsep{\fill}}llcccccccc@{}}
\toprule
\textbf{Localization} & \textbf{Variant} & \textbf{Inv.} & \textbf{Elig.} & \textbf{Valid} &
$\mathbf{e_x}$ \textbf{[cm]} & $\mathbf{e_z}$ \textbf{[cm]} &
\textbf{Succ./elig.} & \textbf{Succ./req.} & \textbf{Time [s]} \\
\midrule
\multirow{3}{*}{Sim.\ GNSS}
& Map only     & 12 & 42 & 41 & $12.46\pm6.45$ & $3.74\pm3.34$ & 0/42 (0.00\%)    & 0/54 (0.00\%)    & $4.44\pm0.43$ \\
& Anchor       & 0  & 54 & 54 & $12.94\pm7.28$ & $3.23\pm3.22$ & 2/54 (3.70\%)    & 2/54 (3.70\%)    & $4.46\pm0.43$ \\
& Anchor+servo & 9  & 45 & 42 & $\mathbf{1.81\pm1.36}$ & $\mathbf{2.00\pm1.40}$ & \textbf{41/45 (91.11\%)} & \textbf{41/54 (75.93\%)} & $8.81\pm2.35$ \\
\midrule
\multirow{3}{*}{Point-LIO}
& Map only     & 6  & 48 & 45 & $7.43\pm5.94$ & $13.29\pm3.47$ & 5/48 (10.42\%)   & 5/54 (9.26\%)    & $7.08\pm0.85$ \\
& Anchor       & 4  & 50 & 48 & $3.91\pm2.45$ & $3.23\pm2.48$ & 22/50 (44.00\%)  & 22/54 (40.74\%)  & $5.13\pm0.71$ \\
& Anchor+servo & 11 & 43 & 39 & $\mathbf{2.32\pm1.80}$ & $\mathbf{2.26\pm1.25}$ & \textbf{37/43 (86.05\%)} & \textbf{37/54 (68.52\%)} & $9.79\pm2.96$ \\
\bottomrule
\end{tabular*}
\end{table*}
Under simulated GNSS, Anchor+servo achieves 91.11\% success over eligible trials (75.93\% of all requested bins) with mean errors of 1.81 and 2.00~cm, while Anchor alone helps little. Map only and Anchor have nearly identical horizontal errors (12.46 and 12.94~cm) even under idealized localization, which points to a systematic offset, most likely from the navigation stopping tolerance, rather than localization noise; local refinement removes it.
Under Point-LIO, Anchor improves success from 10.42\% to 44.00\% (9.26\% to 40.74\% of requested bins), and Anchor+servo to 86.05\% (68.52\%), with mean errors of 2.32 and 2.26~cm. Anchor+servo has the most invalid trials (9 and 11), but reporting success over all 54 requested bins shows that excluding them does not change the ranking. Anchoring thus compensates for localization uncertainty, and refinement mainly improves final accuracy. A Map+servo variant, which would further separate the two effects, is left for future work.

\subsubsection{E2: Narrow-aisles Collision Avoidance}

E2 evaluates navigation safety in narrow aisles using 30 paired trials
per configuration. Success and collision-free rate are defined in the caption of Table~\ref{tab:navigation_safety}. Clearance is computed over collision-free trials, while path
length is reported over successful trials only.

\begin{table*}[!t]
\caption{E2: Narrow-aisles navigation over 30 paired trials. Success: goal within 0.60~m in 20~s without contact; Coll.-free: no contact, regardless of goal arrival; (N): trials in each statistic.}
\label{tab:navigation_safety}
\centering
\footnotesize
\setlength{\tabcolsep}{2pt}
\renewcommand{\arraystretch}{1.05}
\begin{tabularx}{\textwidth}{
    >{\raggedright\arraybackslash}p{0.12\textwidth}
    >{\centering\arraybackslash}X
    >{\centering\arraybackslash}X
    >{\centering\arraybackslash}X
    >{\centering\arraybackslash}X
    >{\centering\arraybackslash}X
    }
\toprule
\textbf{Configuration}
& $\mathbf{d_{\mathrm{safe}}}$ \textbf{[m]}
& \textbf{Success}
& \textbf{Coll.-free}
& \textbf{Min. clearance [m] (N)}
& \textbf{Path [m] (N)} \\
\midrule

Straight line
& n/a
& 17/30 (56.7\%)
& 17/30 (56.7\%)
& $0.096 \pm 0.056$ (17)
& $1.64 \pm 0.11$ (17) \\

Bumper only
& 0.50
& 18/30 (60.0\%)
& 18/30 (60.0\%)
& $0.088 \pm 0.056$ (18)
& $1.41 \pm 0.03$ (18) \\

Planner only
& n/a
& 17/30 (56.7\%)
& 29/30 (96.7\%)
& $0.112 \pm 0.081$ (29)
& $1.73 \pm 0.67$ (17) \\

Planner + bumper
& 0.35
& 16/30 (53.3\%)
& \textbf{30/30 (100.0\%)}
& $0.117 \pm 0.075$ (30)
& $1.85 \pm 1.25$ (16) \\

Planner + bumper
& 0.50
& 16/30 (53.3\%)
& 28/30 (93.3\%)
& $0.112 \pm 0.065$ (28)
& $1.68 \pm 0.70$ (16) \\

Planner + bumper
& 1.00
& 1/30 (3.3\%)
& 8/30 (26.7\%)
& $0.006 \pm 0.017$ (8)
& 1.48 (1) \\

\bottomrule
\end{tabularx}%
\end{table*}

Planner-based navigation substantially improves collision avoidance.
The planner-only configuration reaches 96.7\% collision-free trials,
while planner + bumper with $d_{\mathrm{safe}}=0.35$~m achieves
100\%. However, goal success remains around 53--57\% because several
collision-free runs terminate by timeout, so collision avoidance and mission completion must be read separately: with $d_{\mathrm{safe}}=0.35$~m the planner + bumper is collision-free in 30/30 trials but reaches the goal in only 16/30. The minimum clearance of about 0.1~m leaves little margin for a UAV in narrow aisles.
A large reactive threshold is unsuitable for the narrow aisles. At
$d_{\mathrm{safe}}=1.00$~m, success drops to 3.3\% and the collision-free
rate to 26.7\%, indicating that excessive reactive clearance can produce
conflicting corrections and unstable motion in confined spaces. The A* planner and threshold-based bumper are deliberately simple baselines that may not capture real-world dynamics; planners such as safe flight corridors~\cite{liu2017sfc} can replace them without changing the other stages.

\subsubsection{E3: QR-Based Local Inspection}

E3 evaluates the final inspection stage under different initial offsets
around the nominal capture pose. Three conditions are compared:
\textit{Nominal pose}, \textit{Perturbed pose}, and \textit{With local
alignment}. Each condition is evaluated over the 54 target bins.

\begin{table}[!t]
\caption{E3: QR-based local inspection (mean $\pm$ std over 54 valid trials per condition). Decode: a QR payload is decoded; Succ.: the decoded payload matches the expected record.}
\label{tab:e3}
\centering
\footnotesize
\setlength{\tabcolsep}{2pt}
\renewcommand{\arraystretch}{1.08}
\begin{tabular}{@{}lcccc@{}}
\toprule
\textbf{Condition} & $\mathbf{E_{img}}$ \textbf{[px]} & \textbf{Decode [\%]} & \textbf{Succ. [\%]} & \textbf{Time [s]} \\
\midrule
Nominal pose         & $60.58\pm39.39$ & 100.00 & 100.00 & $1.03\pm0.02$ \\
Perturbed pose       & $212.67\pm60.76$ & 98.15 & 98.15 & $1.07\pm0.16$ \\
Local alignment & $\mathbf{24.34\pm24.46}$ & 100.00 & 100.00 & $11.13\pm3.60$ \\
\bottomrule
\end{tabular}
\end{table}

The perturbation raises the mean image-space error from
60.58 to 212.67 pixels; local visual refinement reduces
$E_{\mathrm{img}}$ to 24.34 pixels, below both the
perturbed and nominal conditions.
QR decoding remains highly reliable in all three settings (one failure under the perturbed condition), so the main
benefit of local alignment is viewpoint accuracy rather than decoding rate. This improvement comes
at the cost of additional execution time: alignment raises the inspection time from 1.07 to 11.13~s per bin, while the nominal pose already decodes 100\% of the codes. The cost is justified when the arrival pose is uncertain (E1: only 10--44\% success without servoing under Point-LIO) or a centered viewpoint is required; otherwise refinement could be triggered only when the offset is large or decoding fails.

\section{Conclusion}
\label{sec:conclusion}

This paper presented an integrated UAV warehouse inspection system for GPS-denied, narrow-aisle environments. The coarse-to-fine framework combines fiducial-anchored target localization, obstacle-aware navigation, and QR-based local visual refinement: a rack-level AprilTag and the known rack geometry give the nominal capture pose, and local visual feedback refines the final viewpoint. In a custom Gazebo warehouse, the approach substantially improved final viewpoint accuracy while maintaining reliable QR decoding and collision-aware navigation. These findings are limited to simulation and to simple planning and reactive-safety components. Future work includes a Map+servo ablation, adaptive triggering of the refinement, robustness to dynamic obstacles, tighter integration of anchor observations with state estimation, and validation on a physical UAV.

\bibliographystyle{IEEEtran}
\bibliography{ref}  

\end{document}